\documentclass[pdflatex,lineno,sn-vancouver,Numbered]{sn-jnl}

\usepackage{fix-cm}
\usepackage{manyfoot}
\usepackage{xcolor}
\usepackage{graphicx}
\usepackage{multirow}
\usepackage{makecell}
\usepackage{amsmath,amssymb,amsfonts}
\usepackage{booktabs}
\usepackage{textcomp}
\usepackage{pifont}
\newcommand{\cmark}{\ding{51}}
\newcommand{\xmark}{\ding{55}}

\begin{document}
\title[ProstCam]{ProstCam: Interpretable Prostate Cancer Detection in Micro-Ultrasound under Weak Concept Supervision}

\author*[1,7]{\fnm{Obed} \sur{Dzikunu}}\email{obed@ece.ubc.ca}
\author[2,7]{\fnm{Mohamed} \sur{Harmanani}}
\author[2,7]{\fnm{Zhuoxin} \sur{Guo}}
\author[1,7]{\fnm{Mohammad Mahdi} \sur{Abootorabi}}
\author[2,7]{\fnm{Emese} \sur{Elkind}}

\author[3]{\fnm{Hannes} \sur{Cash}}
\author[4]{\fnm{Ferdinand} \sur{Luger}}
\author[5]{\fnm{Adam} \sur{Kinnaird}}
\author[6]{\fnm{Brian} \sur{Wodlinger}}
\author[2,7]{\fnm{Parvin} \sur{Mousavi}}
\equalcont{Co-senior authorship.}
\author[1]{\fnm{Purang} \sur{Abolmaesumi}}
\equalcont{Co-senior authorship.}

\affil[1]{\orgname{University of British Columbia}, \city{Vancouver}, \country{Canada}}
\affil[2]{\orgname{Queen's University}, \city{Kingston}, \country{Canada}}
\affil[3]{\orgname{ProUro Berlin}, \city{Berlin}, \country{Germany}}
\affil[4]{\orgname{Ordensklinikum Linz}, \city{Linz}, \country{Austria}}
\affil[5]{\orgname{University of Alberta}, \city{Edmonton}, \country{Canada}}
\affil[6]{\orgname{Exact Imaging}, \city{Markham}, \country{Canada}}
\affil[7]{\orgname{Vector Institute}, \city{Toronto}, \country{Canada}}

\abstract{
\textbf{Purpose:}
Micro-ultrasound ($\mu$US) is a high-resolution, accessible alternative to MRI for guiding prostate biopsies, but its interpretation requires specialized expertise and relies on subjective 1–5 clinical risk scoring (PRI-MUS). While deep learning can automate clinically significant prostate cancer (csPCa) detection, existing models are often ``black boxes" that cannot explain which imaging features drive their predictions. We propose ProstCam, an interpretable model that predicts csPCa through clinician-defined visual patterns, treated as learned concepts, and produces spatial risk maps without requiring manual concept annotations or pathology-based spatial supervision.

\noindent\textbf{Methods:}
From each $\mu$US frame, ProstCam predicts 11 clinical PRI-MUS visual patterns (e.g., tissue texture, shadowing), which feed into separate branches to predict the 1–5 risk score and cancer directly. Rather than requiring costly manual labels for each pattern, ProstCam learns them weakly from routine operator-assigned risk scores. To handle human grading uncertainty between adjacent risk scores, we use biopsy tumor percentage to statistically soften borderline score targets. Spatial evidence maps are generated post hoc via signed Grad-CAM. We evaluated ProstCam on 2,161 biopsy cores (155 patients) across three medical centers using leave-one-center-out validation.

\textbf{Results:}
Using images alone, ProstCam matched black-box models and outperformed the strongest interpretable baseline by 9.1\% (72.0\% vs 62.9\% AUROC, $p < 0.001$). Adding patient age and PSA yielded the highest accuracy across all evaluated methods at the core and patient levels. ProstCam’s predicted concepts agreed more closely with clinically assigned concepts than the leading baseline (64.6\% vs. 52.7\% AUROC, $p < 0.01$). Crucially, it distinguished cancer within identically scored intermediate-risk cores (68.7\% AUROC), while target softening boosted high-risk core AUROC by 4.5 percentage points. 

\textbf{Conclusion:}
ProstCam achieves state-of-the-art, interpretable prostate cancer detection using only routine clinical risk scores, offering transparent visual and spatial evidence that complements clinician assessments.
}

\keywords{Concept bottleneck model, micro-ultrasound, prostate cancer, interpretability, PRI-MUS, label uncertainty}

\maketitle

\section{Introduction}\label{sec:intro}

Prostate cancer diagnosis relies on histopathological grading of tissue obtained by needle biopsy under transrectal ultrasound (TRUS) guidance. Because conventional ultrasound poorly localizes cancer, systematic sampling is used, which can miss clinically significant prostate cancer (csPCa). Multiparametric MRI (mpMRI) enables targeted biopsy \cite{kasivisvanathan2018precision}, but its cost and limited availability restrict patient access.

Micro-ultrasound ($\mu$US) operates at higher transducer frequencies (29 MHz) than conventional TRUS, and achieves sensitivity for csPCa comparable to mpMRI-guided biopsy \cite{kinnaird2025optimum}. However, interpreting $\mu$US requires specialized expertise, limiting its widespread clinical adoption. Clinicians score suspicious regions using PRI-MUS (Prostate Risk Identification using Micro-Ultrasound)~\cite{ghai2016primus}, a $1-5$ scale defined by visual patterns that is subject to observer variability. These challenges have motivated deep-learning methods for automated cancer detection directly from $\mu$US~\cite{,wilson2024prostnfound,wilson2026prostnfoundplus,abootorabi2026learning}.

Existing black-box models use core-level \emph{involvement}, defined as the proportion of the biopsy needle trace occupied by cancer, to provide weak spatial supervision for cancer risk maps. Specifically, pixel-level predictions within the needle trace are aggregated into a single value and trained to match the core's involvement label. Because the loss constrains only the aggregated value, it does not determine where the model should place its spatial evidence often resulting in diffuse, uniform activations. Moreover, the predicted risk map indicates where the model responds, but not which visual patterns support its prediction, limiting clinical interpretability.

These limitations motivate a concept-based formulation of $\mu$US csPCa detection, in which predictions are made through clinically meaningful visual patterns rather than an uninterpretable risk map. Concept bottleneck models (CBMs) \cite{koh2020concept} provide this framework by predicting concepts from an image and deriving the final outcome from those concepts. PRI-MUS provides a clinically established vocabulary for this purpose. Consequently, weak concept supervision can be derived from the operator-assigned PRI-MUS score of each image, using the visual patterns associated with that score as target concepts without requiring additional manual annotations.

A naive PRI-MUS-based CBM faces three limitations. First, adjacent PRI-MUS scores can be difficult to distinguish, contributing to inter-reader variability in score assignment. Second, a sequential approach that predicts a discrete PRI-MUS score before performing cancer risk stratification makes the cancer prediction dependent on the accuracy of this intermediate classification, potentially limiting discrimination. Third, each image receives a single PRI-MUS score based on its dominant pattern, although multiple patterns may coexist within an image and each score encompasses several possible patterns. Deriving binary concept targets directly from the assigned score therefore does not account for which patterns are actually present in each image.

We propose ProstCam, which addresses these limitations using a shared bottleneck of 11 PRI-MUS concepts read by two parallel heads: a PRI-MUS head and a cancer head. The PRI-MUS head anchors the learned concepts to the clinical vocabulary, while the cancer head predicts pathology outcomes directly from the continuous concept activations, allowing it to weigh individual visual patterns without relying on a discrete PRI-MUS score.

\begin{figure}[t]
\centering
\includegraphics[width=\textwidth]{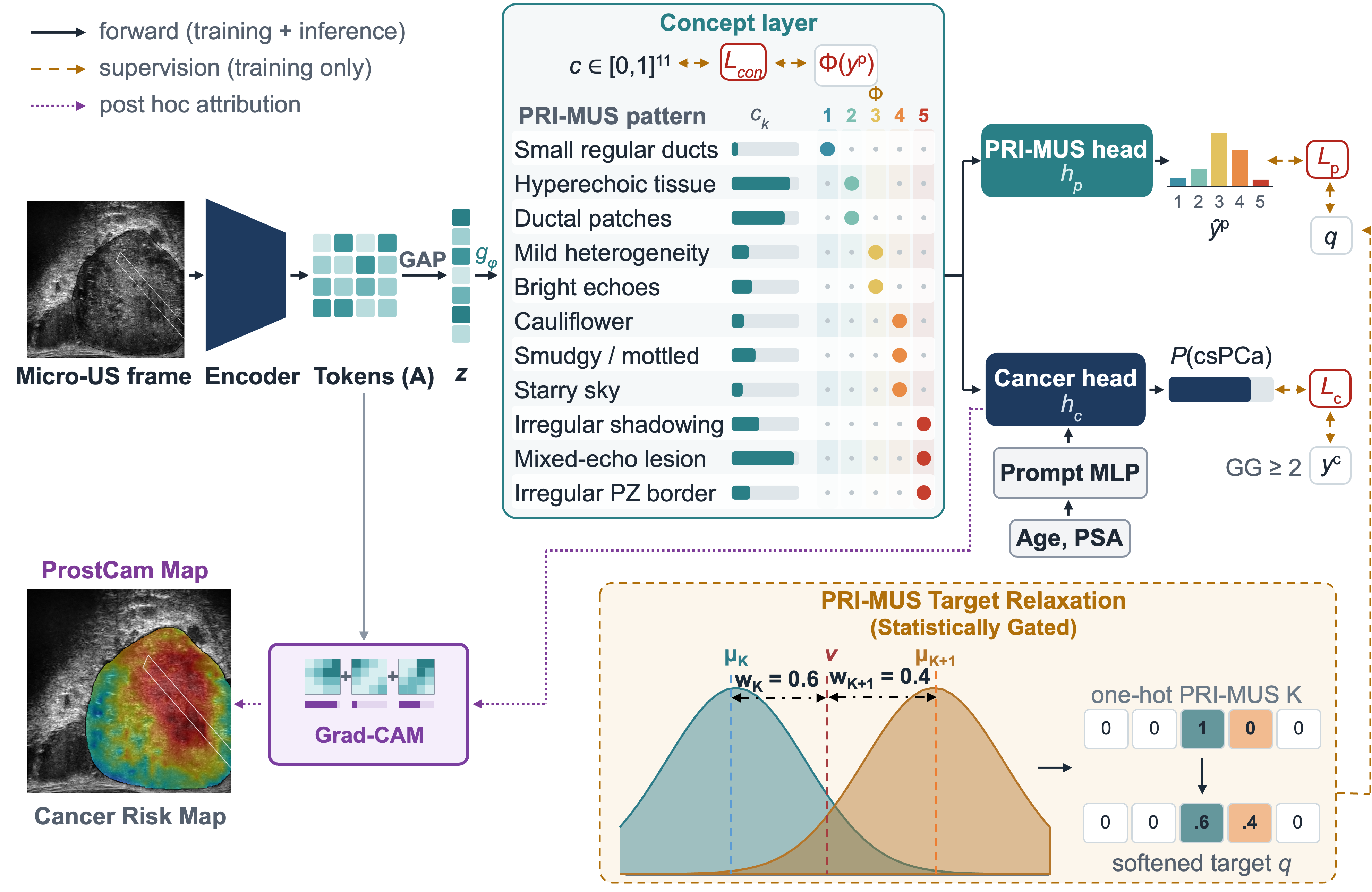}
 \caption{Overview of ProstCam. \textbf{Top:} An image encoder maps a $\mu$US frame to 11 concept activations $c$, weakly supervised by the score-to-concept mapping $\Phi$. Separate PRI-MUS and cancer heads predict the operator-assigned score and csPCa, respectively, with optional age and PSA inputs to the cancer head. Activation bars are illustrative. \textbf{Bottom right:} Involvement-based target relaxation shifts concept targets toward the next PRI-MUS score at statistically separable boundaries. \textbf{Bottom left:} Signed Grad-CAM of the cancer head's log-odds with respect to image tokens $A$.}\label{fig:prostcam}
\end{figure}

During training, ProstCam also repurposes the pathology involvement label to refine concept supervision. Because operator PRI-MUS scores can be uncertain at adjacent-score boundaries, we used involvement as an independent histopathological signal to resolve label ambiguity. For each adjacent score pair, we test whether involvement statistically discriminates between the categories on the training set and adjust training targets only at supported boundaries, shifting target mass upward toward the higher score in proportion to involvement (Fig. \ref{fig:prostcam}). Finally, rather than relying on involvement-supervised risk maps, localized spatial evidence is obtained post hoc directly from the cancer head via signed Grad-CAM \cite{selvaraju2017gradcam}. Our contributions are:
\begin{enumerate}

\item A novel method to \textbf{weakly supervising concept-based $\mu$US csPCa detection} using routine operator-assigned PRI-MUS scores, eliminating individual concept annotations while matching black-box models and substantially outperforming existing CBMs.

\item An \textbf{interpretable framework} for csPCa detection from micro-US that combines intermediate PRI-MUS concepts with a gradient-derived spatial risk map, providing both the clinical concepts behind each prediction and their spatial grounding in the image.

\item A \textbf{multi-centre robustness evaluation} using leave-one-centre-out (LOCO) validation, benchmarking ProstCam against black-box and CBM baselines and assessing its predictions against expert-identified concepts and operator-assigned PRI-MUS scores.

\end{enumerate}

\section{Methods}\label{sec:methods}

\textbf{Data:} We used data from a multicentre clinical trial (2021–2024; NCT05220501) acquired using the ExactVu $\mu$US system (Exact Imaging, Markham, Canada) \cite{kinnaird2025optimum}. The cohort comprised 155 patients and 2,161 cores from three centres: Centre A (transrectal, 76 patients, 1,112 cores), Centre B (transrectal, 40 patients, 541 cores), and Centre C (transperineal, 39 patients, 508 cores). Overall $\text{csPCa}$ prevalence was 17.1\%, defined as ISUP Grade Group (GG) $\geq2$; GG1 cores were classified as negative. Each core had an operator-assigned PRI-MUS score $y^p\in\{1,\ldots,5\}$, a needle-trace mask, and histopathological assessment of GG and tumour involvement $v\in[0,1]$. PRI-MUS scores 1–5 accounted for 343 (15.9\%), 1,156 (53.5\%), 225 (10.4\%), 172 (8.0\%), and 265 (12.3\%) cores, respectively.

For each core, we extracted the last sagittal B-mode frame before needle entry (28-mm depth, 46.06-mm width) and co-registered with the needle trace. Frames were resized from $1372\times833$ to $512\times512$ using bilinear interpolation and normalized to $[0,1]$. Models were evaluated using LOCO cross-validation.

\textbf{Shared concept bottleneck:} A DINOv3 ViT-L/16 encoder \cite{simeoni2025dinov3} maps each frame to a $32\times32$ grid of 1,024-dimensional patch tokens, which are global-average-pooled to $z\in\mathbb{R}^{1024}$. A two-layer MLP $g_{\phi}$ then projects $z$ to the concept vector:
\begin{equation}
c=\sigma(g_{\phi}(z))\in[0,1]^{11}
\end{equation}
comprising one unit per PRI-MUS pattern. These concepts are read by two separate two-layer MLP heads: a 5-way PRI-MUS head $h_{p}$ and a binary cancer head $h_{c}$. All image information reaching either head must pass through the concept bottleneck $c$.

Concept targets are derived from operator-assigned PRI-MUS scores using a fixed mapping $\Phi$~\cite{ghai2016primus}, which assigns each core a multi-hot target corresponding to the visual patterns associated with its score (Table~\ref{tab:primus_concepts}). This provides weak, class-level supervision rather than individual pattern annotations, as a core may exhibit only a subset of the patterns associated with its score. Thus, $\Phi$ anchors the learned concepts to the clinical PRI-MUS vocabulary without requiring manual concept annotations.

\begin{table}[t]
\centering
\caption{Mapping between PRI-MUS scores and associated visual patterns and concept labels.}
\label{tab:primus_concepts}
\begin{tabular}{c p{8.2cm} c}
\toprule
\textbf{PRI-MUS} & \textbf{Associated Visual Patterns} & \textbf{Concepts} \\
\midrule
1 & Small regular ducts & $c_1$ \\
2 & Hyperechoic tissue; ductal patches & $c_2, c_3$ \\
3 & Mild heterogeneity; bright echoes & $c_4, c_5$ \\
4 & Cauliflower; mottled texture; starry sky & $c_6, c_7, c_8$ \\
5 & Irregular shadowing; mixed-echo lesion; \newline irregular prostate/PZ border & $c_9, c_{10}, c_{11}$ \\
\bottomrule
\end{tabular}
\end{table}

\textbf{Dual-head supervision with clinical inputs:}
Training minimizes
\begin{equation}
\mathcal{L} = \mathcal{L}_{\mathrm{con}} + \mathcal{L}_{\mathrm{p}} + \mathcal{L}_{\mathrm{c}},
\label{eq:total}
\end{equation}
where $\mathcal{L}_{\mathrm{con}}$ is the mean binary cross-entropy between $c$ and
$\Phi(y^{\mathrm{p}})$, $\mathcal{L}_{\mathrm{p}}$ the cross-entropy between
$h_{\mathrm{p}}(c)$ and the PRI-MUS target $q$ (one-hot unless relaxed), and $\mathcal{L}_{\mathrm{c}}$ the binary cross-entropy between
$h_{\mathrm{c}}\big(c, e(a)\big)$ and $y^{\mathrm{c}}$.

The clinical inputs $a = (a_{\mathrm{age}}, a_{\mathrm{PSA}})$ are min--max scaled, passed through a two-layer MLP each, and projected by a shared linear layer to 8 dimensions. The resulting 16-dimensional embedding $e(a)$ is concatenated with $c$ at the input of $h_{\mathrm{c}}$. The concept layer and PRI-MUS head never receive $a$, so $c$ and $h_{\mathrm{p}}(c)$ are functions of the image alone. The ProstCam image-only variant omits $e(a)$.

$\mathcal{L}_{\mathrm{con}}$ and $\mathcal{L}_{\mathrm{p}}$ anchor $c$ to the PRI-MUS
vocabulary and score categories; $\mathcal{L}_{\mathrm{c}}$ lets activations depart from
the class template where the pathology outcome warrants it, for example when a core with a low PRI-MUS score contains a high-risk visual pattern. Because the cancer head reads $c$ rather than the predicted PRI-MUS score, its prediction does not depend on $h_{\mathrm{p}}$ resolving adjacent scores.

\textbf{Involvement as PRI-MUS label uncertainty:} PRI-MUS scoring varies between readers, particularly between adjacent scores, and a
one-hot target imposes that uncertain assignment on the shared layer. For a core assigned score $k$ at an eligible boundary, with pathology involvement $v$,
let $\mu_j$ be the training-split mean involvement of cores with score $j$. The target is

\begin{equation}
q(j) = \frac{e^{-\tfrac{(v - \mu_j)^2}{2\sigma^2}}}
{\sum_{r \in \{k,\,k+1\}} e^{-\tfrac{(v - \mu_r)^2}{2\sigma^2}}},
\qquad j \in \{k,\, k{+}1\},
\label{eq:kernel}
\end{equation}

and $q(j)=0$ otherwise, so the score whose mean involvement is closer to $v$ receives more
mass. Relaxation is upward only as needle undersampling can lower the measured involvement
of a lesion but not raise it. However, a boundary is eligible only when involvement differs between the
two scores on the training split (two-sided Mann--Whitney $U$, Bonferroni-corrected
$p<0.05$ over the four boundaries). The bandwidth is $\sigma = s_v/4$, with $s_v$ the
pooled within-class standard deviation of involvement for scores $k$ and $k{+}1$. All
quantities are estimated on the training split, and involvement is never needed at
inference.

\textbf{Spatial attribution:} Because ProstCam is trained without spatial supervision on the study cohort, we generate spatial evidence maps post hoc using a signed Grad-CAM of the cancer head's log-odds $t = l_{1}^{c} - l_{0}^{c} = \log(\hat{p}^{c}/(1-\hat{p}^{c}))$ with respect to the $32\times32$ token grid $A$:
\begin{equation}
\alpha_{d}=\frac{1}{HW}\sum_{i,j}\frac{\partial t}{\partial A_{ijd}}, \quad M_{ij}=\sum_{d}\alpha_{d}A_{ijd}
\end{equation}
We omit the standard final ReLU activation of conventional Grad-CAM because $M$ is predominantly negative across the entire grid for most cores, and a ReLU would discard valuable spatial variation. The resulting map $M$ is min-max normalized over the grid to display relative attribution.

\subsection{Implementation and evaluation}\label{sec:experiments}

\textbf{Training:} A DINOv3 encoder initialized from natural-image weights~\cite{simeoni2025dinov3} was first fine-tuned as part of a dense detector on an independent multicentre cohort (NCT02079025; 5,479 cores, 693 patients, 16\% csPCa), comprising systematic biopsies without PRI-MUS scores and with no patient overlap with the study cohort. The resulting encoder initialized both ProstCam and DINO-FT, ensuring a shared initialization. Within each LOCO training split, ProstCam was trained using 5-fold cross-validation for 50 epochs with AdamW (weight decay 0.01, batch size 8), freezing the encoder for the first 2 epochs. Learning rates were ($10^{-4}$) for the concept layer and prediction heads and ($10^{-5}$) for the encoder. The checkpoint with the highest validation AUROC for csPCa prediction was selected for evaluation and spatial mapping. The code can be accessed at: https://github.com/ObedDzik/ProstCam.git.

\textbf{Relaxation Scope:} Involvement statistically distinguished only the PRI-MUS 2-to-3 and 3-to-4 boundaries. Inner validation favoured relaxing the 3-to-4 boundary alone over relaxing both (AUROC $76.2(\pm)2.5\%$ vs. $74.6(\pm)2.2\%$), so this setting was fixed across experiments. Relaxation therefore affected only PRI-MUS 3 training cores (225 cores, 10.4\% of the study cohort).

\textbf{Baselines:} Black-box baselines included ProstNFound+ \cite{wilson2026prostnfoundplus}, ProstRL \cite{abootorabi2026learning}, GuideUS \cite{elghareb2026guide}, and DINO-FT. All used the same encoder initialization and multicentre fine-tuning data. DINO-FT provided a controlled comparison, using the shared DINOv3 encoder with a UNETR mask-and-class decoder \cite{hatamizadeh2022unetr} trained with involvement-based spatial supervision. Concept bottleneck baselines included PCBM-h \cite{yuksekgonul2023posthoc}, AdaCBM \cite{chowdhury2024adacbm}, Explicd \cite{gao2024explicd}, and VLG-CBM \cite{srivastava2024vlgcbm}. These used a LAION CLIP ViT-L/14 backbone and the same 11 PRI-MUS descriptors under the same LOCO splits. For Explicd, descriptors were grouped into three criteria with five mutually exclusive options, supervised using a mapping derived from the csPCa label.

\textbf{Metrics:} We report core- and patient-level AUROC, balanced accuracy, and sensitivity at 60\% specificity, with patient-level probabilities defined as the maximum across a patient's cores. Five-fold ensemble predictions are averaged per core, and metrics are computed separately for each held-out centre and reported as mean \(\pm\) standard deviation. Statistical comparisons use paired bootstrap resampling (2,000 resamples), sampling patients with replacement within each centre and recomputing mean performance across centres. Image-only ProstCam is compared with image-only DINO-FT and Explicd, with Holm correction; ProstCam with clinical inputs is compared with DINO-FT with clinical inputs. All tests are two-sided, with \(p<0.05\).

\section{Results}\label{sec:results}
\textbf{Detection performance and spatial evidence:} From images alone, ProstCam reached core and patient AUROCs of 72.0\% and 69.2\%, against 70.5\% and 66.4\% for DINO-FT, which shares its encoder and initialization but predicts densely without a bottleneck (Table \ref{tab:main}). The
concept bottleneck thus costs no detection performance. ProstCam significantly exceeded Explicd, the strongest concept bottleneck baseline core AUROC (62.9\%), and all other CBMs by a wide margin. With age and PSA, ProstCam achieved the highest value of every metric among all methods, with core and patient AUROCs of 75.7\% and 75.0\% against 74.9\%
and 73.9\% for DINO-FT with the same inputs. The operator's PRI-MUS reading gave 75.4\% and 71.4\%.

\begin{table}[t]
\centering
\caption{LOCO csPCa detection: Mean\,$\pm$\,SD across held-out centres. Clin.: age and PSA as inputs. B.Acc.: balanced accuracy; Sen@60: sensitivity at 60\% specificity. Best model per column in bold.}\label{tab:main}
\footnotesize
\setlength{\tabcolsep}{2.2pt}
\begin{tabular}{@{}lccccccc@{}}
\toprule
& & \multicolumn{3}{c}{Core level} & \multicolumn{3}{c}{Patient level} \\
\cmidrule(lr){3-5}\cmidrule(lr){6-8}
Method & Clin. & AUROC & B.Acc. & Sen@60 & AUROC & B.Acc. & Sen@60 \\
\midrule
ProstNFound+ \cite{wilson2026prostnfoundplus} & \checkmark & $68.5\pm2.4$ & $66.4\pm2.7$ & $69.7\pm5.0$ & $66.1\pm8.7$ & $68.2\pm5.5$ & $64.9\pm10.7$ \\
ProstRL \cite{abootorabi2026learning}       & \checkmark & $72.3\pm7.0$ & $68.9\pm5.5$ & $71.1\pm13.3$ & $70.0\pm4.4$ & $71.3\pm2.8$ & $68.5\pm3.9$ \\
GuideUS \cite{elghareb2026guide}          & \checkmark & $66.9\pm6.7$ & $64.6\pm5.1$ & $65.7\pm10.7$ & $71.8\pm7.2$ & $70.1\pm4.3$ & $63.7\pm6.7$ \\
DINO-FT & --         & $70.5\pm5.2$ & $67.9\pm2.6$ & $73.0\pm6.8$ & $66.4\pm3.2$ & $66.1\pm1.9$ & $61.7\pm8.5$ \\
DINO-FT & \checkmark & $74.9\pm6.2$ & $70.4\pm4.3$ & $75.7\pm6.8$ & $73.9\pm8.6$ & $73.8\pm7.9$ & $70.7\pm9.1$ \\
\midrule
VLG-CBM \cite{srivastava2024vlgcbm} & -- & $54.2\pm6.0$ & $56.4\pm4.5$ & $42.9\pm10.4$ & $48.6\pm5.1$ & $55.6\pm3.8$ & $40.7\pm6.7$ \\
AdaCBM \cite{chowdhury2024adacbm} & -- & $57.2\pm4.9$ & $58.4\pm4.5$ & $50.8\pm6.3$ & $59.3\pm7.1$ & $62.4\pm2.4$ & $48.7\pm12.9$ \\
PCBM-h \cite{yuksekgonul2023posthoc} & -- & $54.1\pm5.2$ & $55.3\pm3.3$ & $45.6\pm7.2$ & $52.4\pm3.6$ & $57.3\pm4.0$ & $45.6\pm9.6$ \\
Explicd \cite{gao2024explicd} & -- & $62.9\pm4.7^{*}$ & $62.1\pm4.7^{*}$ & $60.6\pm9.6^{*}$ & $51.9\pm6.6$ & $59.2\pm2.5$ & $44.8\pm10.6$ \\
\midrule
\textbf{ProstCam (ours)} & --         & $72.0\pm7.4$ & $69.2\pm6.3$ & $73.8\pm10.1$ & $69.2\pm7.4$ & $69.0\pm5.6$ & $64.9\pm10.7$ \\
\textbf{$^{\ddagger}$ProstCam (ours)} & \checkmark & $\mathbf{75.7\pm5.4}$ & $\mathbf{71.5\pm3.5}$ & $\mathbf{77.5\pm4.8}$ & $\mathbf{75.0\pm10.1}$ & $\mathbf{75.4\pm8.5}$ & $\mathbf{77.7\pm13.9}$ \\
\midrule
PRI-MUS (Expert) & n/a & $75.4\pm2.8$ & $75.4\pm2.8$ & $74.4\pm4.1$ & $71.4\pm6.4$ & $71.4\pm6.4$ & $71.4\pm11.7$ \\
\bottomrule
\end{tabular}

\smallskip
{\footnotesize $^{\ddagger}$ProstCam with clinical inputs.
$^{*}$Significantly lower than image-only ProstCam (Holm-adjusted $p<0.05$).}
\end{table}

\begin{figure}[t]
\centering
\includegraphics[width=\textwidth]{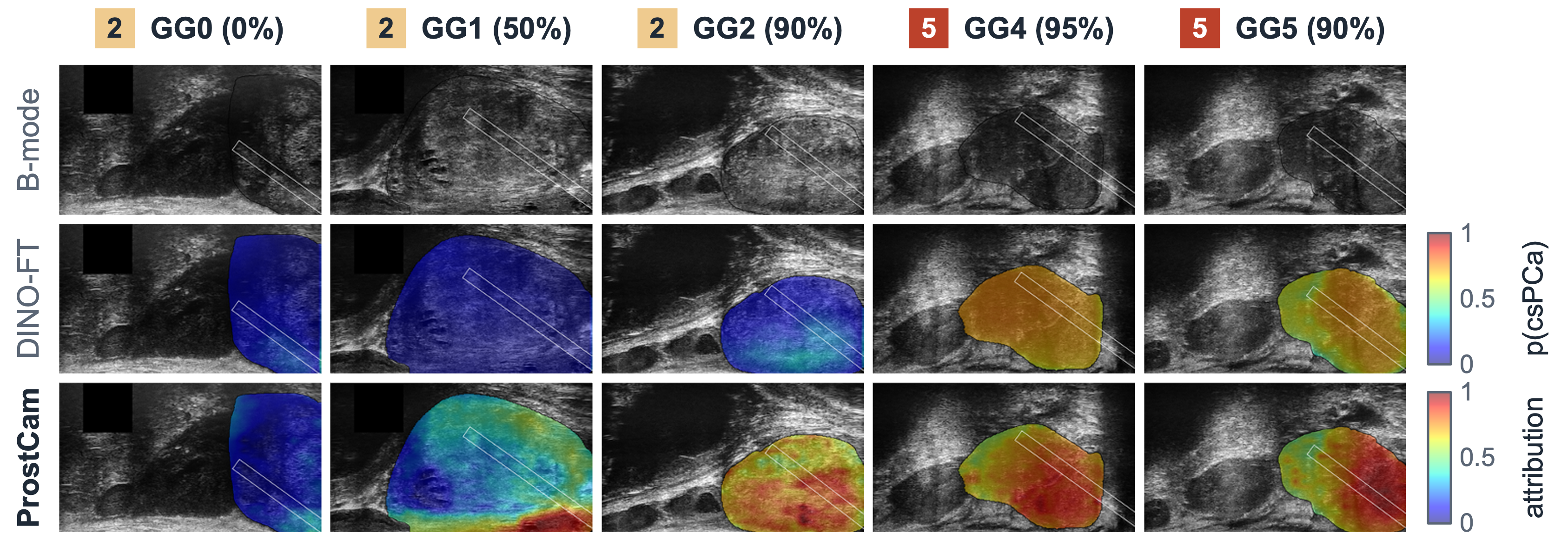}
\caption{Spatial output of DINO-FT and ProstCam. Columns: PRI-MUS score (coloured by risk) and Grade Group (involvement). Rows: B-mode frame with needle trace; DINO-FT csPCa probability map; ProstCam risk map. The two maps show different quantities and have separate colour scales.}
\label{fig:dino-maps}
\end{figure}

Figure \ref{fig:dino-maps} contrasts the spatial output of the two image-only models. DINO-FT, supervised with pooled involvement, produces near-uniform maps: low throughout on the PRI-MUS 2 cores and high throughout on the PRI-MUS 5 cores. ProstCam concentrates its attribution in subregions of the gland, along the needle trace on the cancer cores. On the GG2 core read as PRI-MUS 2, DINO-FT stays low throughout while ProstCam's attribution covers the sampled region.

\textbf{Component analysis:} Table \ref{tab:ablation} removes one component at a time. Removing the concept bottleneck lowered patient AUROC from 75.0\% to 69.9\% and patient Sen@60 from 77.7\% to 64.5\%. Removing the PRI-MUS head, and with it target relaxation, lowered core and patient Sen@60 to 71.9\% and 68.0\% at similar patient AUROC. Removing age and PSA caused the largest AUROC drop at both levels (72.0\% and 69.2\%). Removing target relaxation raised core AUROC to 76.7\% but lowered Sen@60 at both levels. The full model has the highest sensitivity at both levels.

\begin{table}[t]
\centering
\caption{Component analysis (mean\,$\pm$\,SD across held-out centres). Each row removes one component. Inv.: involvement used as pooled spatial supervision (spatial), as PRI-MUS target relaxation (target), or not at all (--). Clin.: age and PSA as inputs. Best in bold.}\label{tab:ablation}
\footnotesize
\setlength{\tabcolsep}{1.8pt}
\begin{tabular}{@{}lcccccccc@{}}
\toprule
& \multicolumn{4}{c}{Components} & \multicolumn{2}{c}{Core level} & \multicolumn{2}{c}{Patient level} \\
\cmidrule(lr){2-5}\cmidrule(lr){6-7}\cmidrule(lr){8-9}
Configuration & \makecell{Concept\\layer} & \makecell{PRI-MUS\\head} & Inv. & Clin. & AUC & Sen@60 & AUC & Sen@60 \\
\midrule
DINO-FT (dense detector) & \xmark & \xmark & spatial & \cmark & $74.9\pm6.2$ & $75.7\pm6.8$ & $73.9\pm8.6$ & $70.7\pm9.1$ \\
\midrule
$-$ concept bottleneck   & \xmark & \cmark & target & \cmark & $74.6\pm6.1$ & $75.0\pm8.2$ & $69.9\pm5.1$ & $64.5\pm16.5$ \\
$-$ PRI-MUS head         & \cmark & \xmark & --     & \cmark & $74.3\pm8.0$ & $71.9\pm13.9$ & $\mathbf{75.5\pm6.9}$ & $68.0\pm12.9$ \\
$-$ target relaxation    & \cmark & \cmark & --     & \cmark & $\mathbf{76.7\pm8.9}$ & $75.0\pm14.3$ & $74.7\pm9.9$ & $76.0\pm12.5$ \\
$-$ clinical inputs      & \cmark & \cmark & target & \xmark & $72.0\pm7.4$ & $73.8\pm10.1$ & $69.2\pm7.4$ & $64.9\pm10.7$ \\
\midrule
$^{\ddagger}$ProstCam    & \cmark & \cmark & target & \cmark & $75.7\pm5.4$ & $\mathbf{77.5\pm4.8}$ & $75.0\pm10.1$ & $\mathbf{77.7\pm13.9}$ \\
\bottomrule
\end{tabular}
\end{table}

\begin{figure}[t]
\centering
\includegraphics[width=\textwidth]{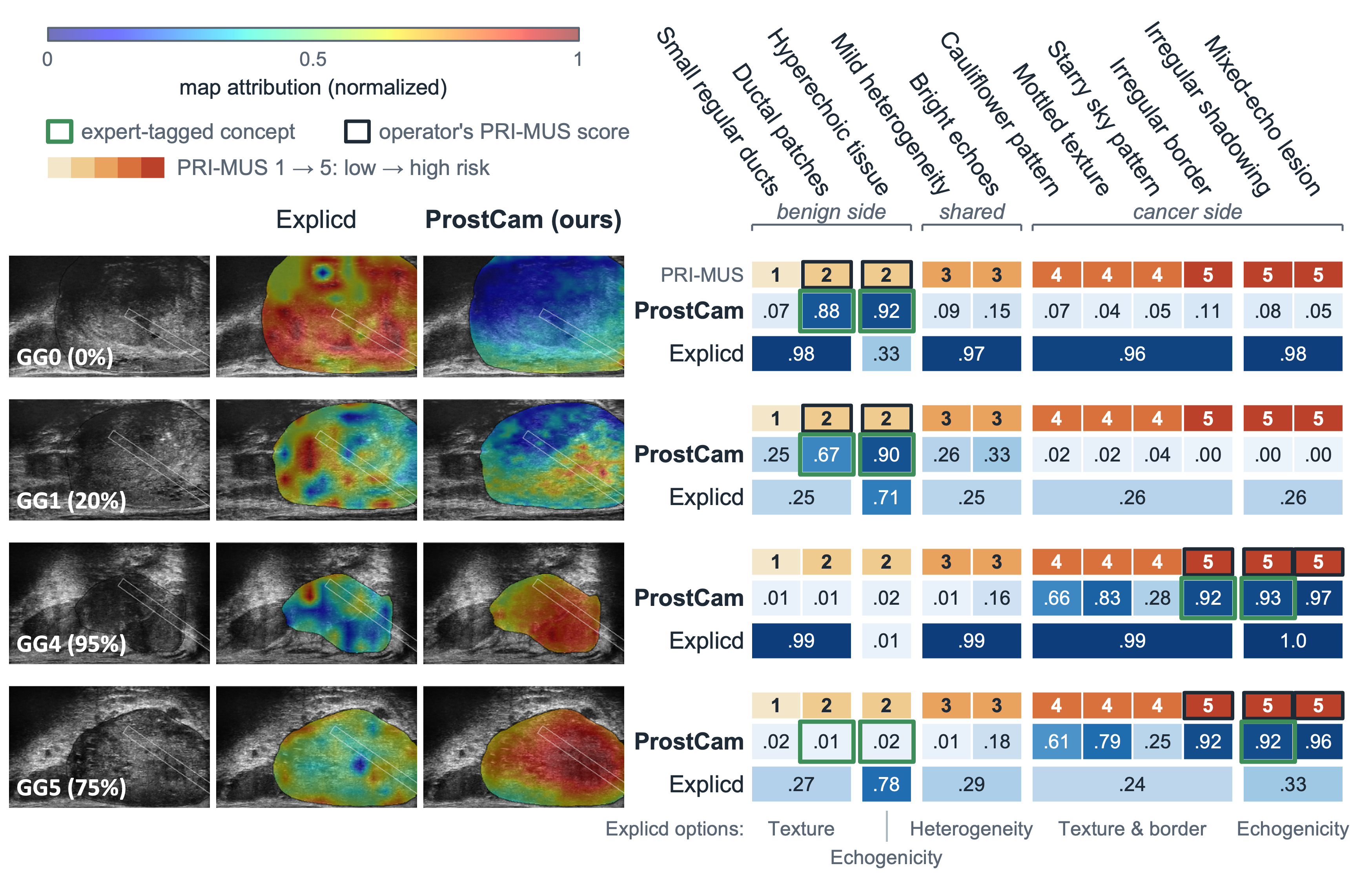}
\caption{Spatial evidence and concept readout of Explicd and ProstCam on four annotated
cores. Left: B-mode frame and Grad-CAM maps of Explicd and ProstCam. Right: PRI-MUS band coloured by the score of each concept, with the operator's score outlined; ProstCam's 11 concept activations, expert-identified concepts framed
in green; Explicd's five options, each spanning the concepts it pools.}
\label{fig:readout}
\end{figure}

\textbf{Concept agreement and information beyond the PRI-MUS reading:}
An expert identified the visual patterns present in 167 cores from 68 patients and Figure \ref{fig:readout} compares the concept activations of ProstCam and Explicd on four representative cores. ProstCam's strongest activations generally correspond to the expert-identified patterns in both benign and cancer cores, whereas Explicd often activates descriptors associated with opposing ends of the PRI-MUS risk scale within the same core. However, ProstCam also misses some expert-identified patterns, including benign descriptors in the GG5 core. This reflects the use of score-level concept templates for training rather than supervision based on the individual patterns present in each core.

\begin{figure}[t]
\centering
\begin{minipage}{0.94\textwidth}
\textbf{(a)}\par\smallskip
\includegraphics[width=0.94\textwidth]{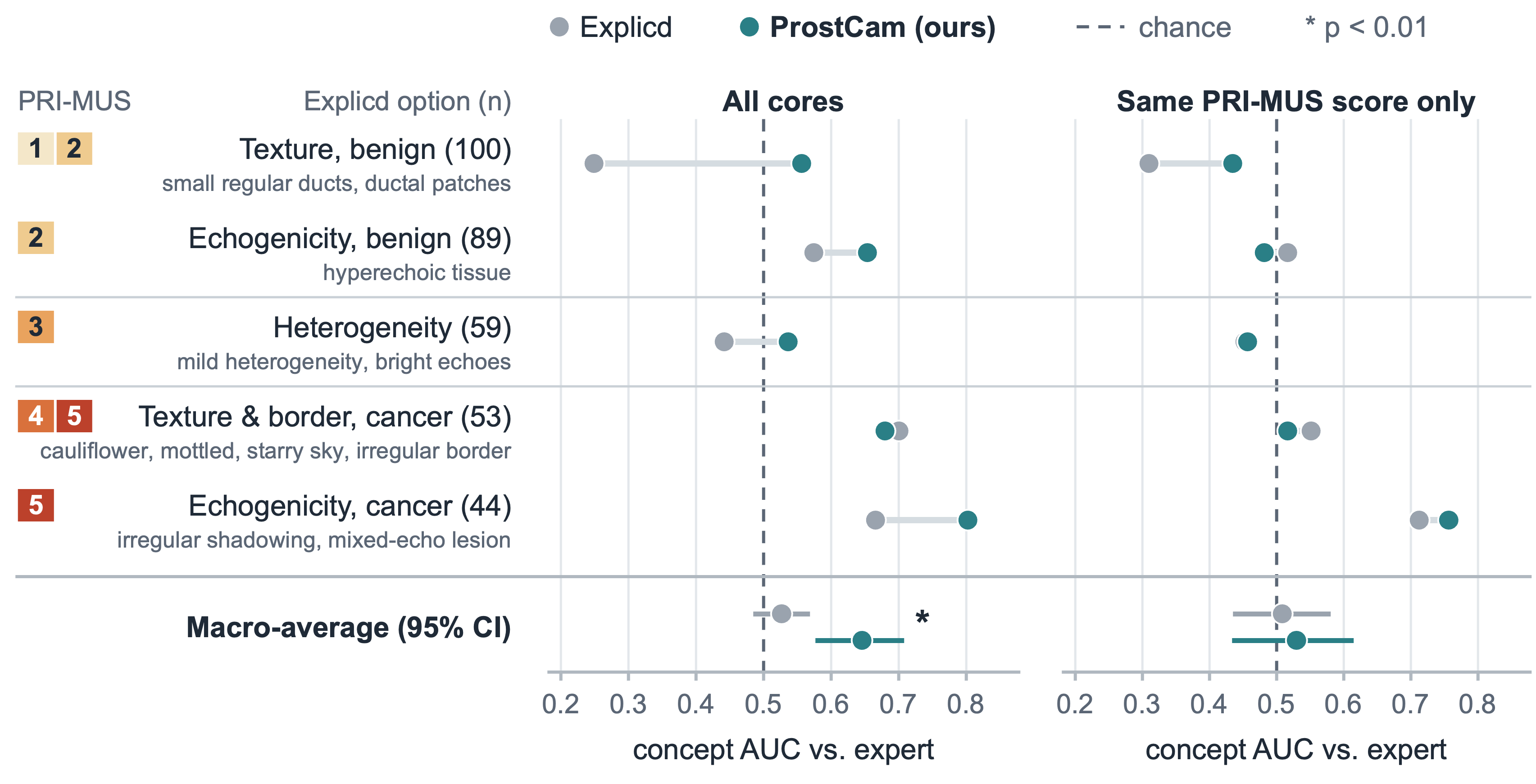}
\end{minipage}

\medskip
\begin{minipage}{0.94\textwidth}
\textbf{(b)}\par\smallskip
\includegraphics[width=0.94\textwidth]{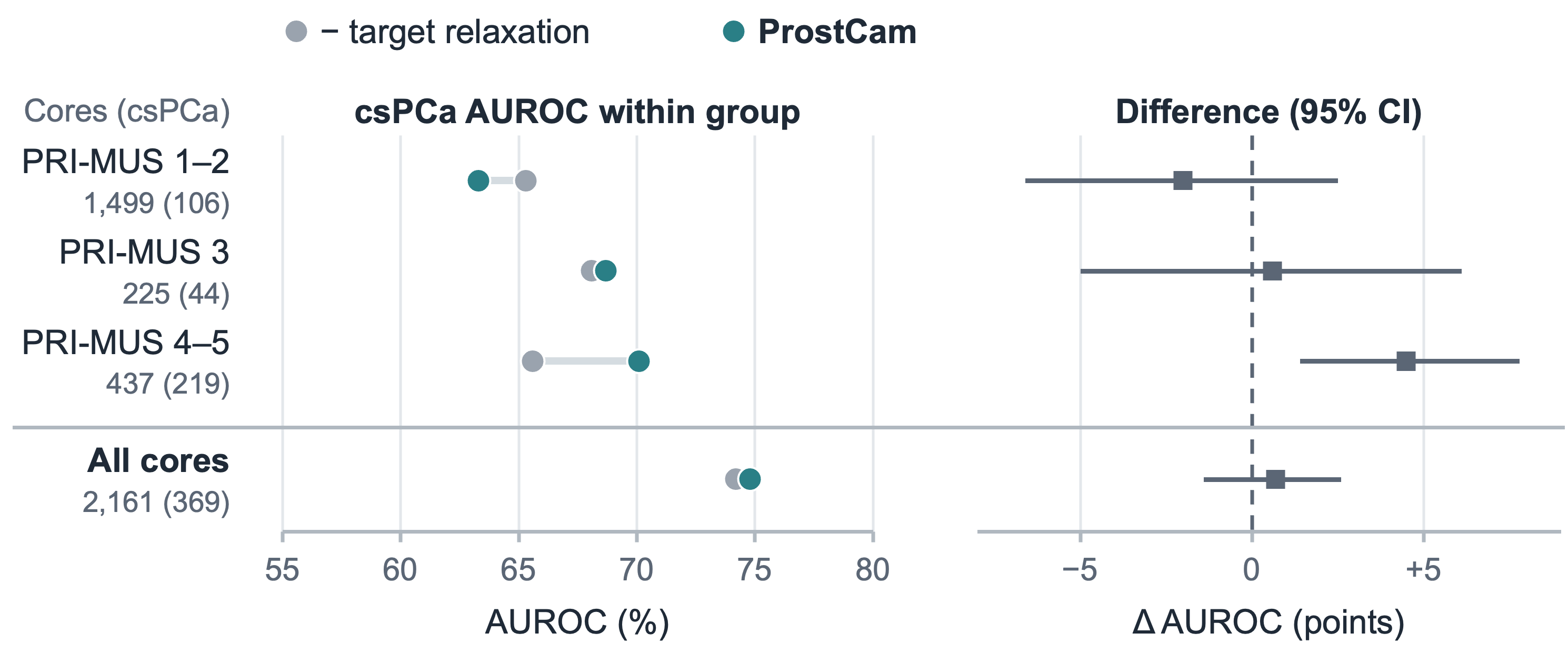}
\end{minipage}
\caption{Concept agreement and csPCa discrimination. (a) AUROC of ProstCam and Explicd against expert-identified patterns (167 cores, 68 patients), across all cores and within PRI-MUS scores. Bottom: macro-average with 95\% patient-level bootstrap CIs; $^{*}p<0.01$. (b) ProstCam csPCa AUROC with and without target relaxation across PRI-MUS groups, and 95\% patient-level bootstrap CIs.}\label{fig:concepts-primus}
\end{figure}

Quantitatively, at Explicd's granularity of five options
(Fig. \ref{fig:concepts-primus}a), ProstCam's macro-averaged concept AUROC was 64.6\% against 52.7\% for Explicd ($+11.9$ points, 95\% CI 5.1--18.0, $p<0.01$). Explicd ranked the benign texture option below chance (24.9\%); ProstCam's largest gains were on that option and on cancer-side echogenicity (80.3\% vs.\ 66.6\%). Restricted to cores sharing a PRI-MUS score, both models fell (53.0\% vs.\ 50.9\%), thus, concept agreement is carried largely by the score, as expected from score-level concept targets.

To assess whether ProstCam provides information beyond the operator-assigned PRI-MUS score, we evaluated its discrimination within groups of cores assigned the same score (Fig. \ref{fig:concepts-primus}b). Within each group, the operator's score alone has no discriminative ability (AUROC 50\%), so any discrimination by ProstCam reflects information beyond the assigned score. ProstCam achieved an AUROC of 68.7\% among equivocal PRI-MUS 3 cores, and 63.3\% and 70.1\% among low-risk (PRI-MUS 1–2) and high-risk (PRI-MUS 4–5) cores, respectively. These results suggest that ProstCam provides additional discrimination within PRI-MUS categories, particularly among equivocal PRI-MUS 3 cores.

Target relaxation affected only PRI-MUS 3 training cores (10.4\% of training cores), selectively shifting their concept targets toward PRI-MUS 4 based on pathology involvement. Its largest benefit was among PRI-MUS 4–5 cores, where AUROC increased by 4.5 percentage points (95\% CI, 1.4–7.8), compared with changes of $-2.0$, $+0.6$, and $+0.7$ points in PRI-MUS 1–2, PRI-MUS 3, and overall, respectively.

\section{Discussion and Conclusion}\label{sec:conclusion}

We present ProstCam, an interpretable framework for microUS-based csPCa detection that learns clinician-defined PRI-MUS concepts from routine operator-assigned scores, without requiring individual concept annotations. To accommodate potential noise and variability in these scores, we introduce an involvement-based target-relaxation strategy that selectively adjusts concept supervision at ambiguous PRI-MUS boundaries. ProstCam combines these concepts with gradient-derived spatial risk maps, providing visual evidence supporting its predictions, without requiring spatial supervision during training. Across three centres, ProstCam yielded competitive performance against black-box models, improved performance over existing concept bottleneck baselines, and had stronger agreement with expert-identified patterns.

A few limitations are worth noting. Concept supervision uses score-associated PRI-MUS patterns rather than core-specific annotations, so predicted activations may not always reflect actual pattern presence. Concept agreement was assessed against a single expert's assessments of 167 cores, limiting evaluation of inter-reader variability. Finally, spatial risk maps lack quantitative validation against pathology due to the absence of spatial cancer annotations.

\section{Declarations}
This work was supported by the Canadian Institutes of Health Research (CIHR), Natural Sciences and Engineering Research Council of Canada (NSERC), Vector Institute, and Advanced Research Computing at the University of British Columbia. P. Abolmaesumi and P. Mousavi hold Canada Research Chairs, and P. Mousavi also holds a Canada CIFAR AI Chair. Brian Wodlinger, Vice President of Clinical and Engineering at Exact Imaging, provided access to the dataset.

\backmatter
\bibliography{references}

\end{document}